%% file: main.tex
\documentclass[10pt,twocolumn,letterpaper]{article}

\usepackage{multirow}
\usepackage[pagenumbers]{cvpr}
\usepackage{cuted}
\usepackage{caption}

\definecolor{cvprblue}{rgb}{0.21,0.49,0.74}
\usepackage[pagebackref,breaklinks,colorlinks,allcolors=cvprblue]{hyperref}

\title{PACE: Proxy-Assisted Continuous Exploration for UAV Active Scene Reconstruction}

\author{
Yixuan Han \qquad Guo Pu \qquad Zhouhui Lian\\[4pt]
Wangxuan Institute of Computer Technology, Peking University
}

\begin{document}
\maketitle
\begin{strip}
    \captionsetup{hypcap=false}
    \vspace*{-10pt}
    \centering
    \includegraphics[width=\textwidth]{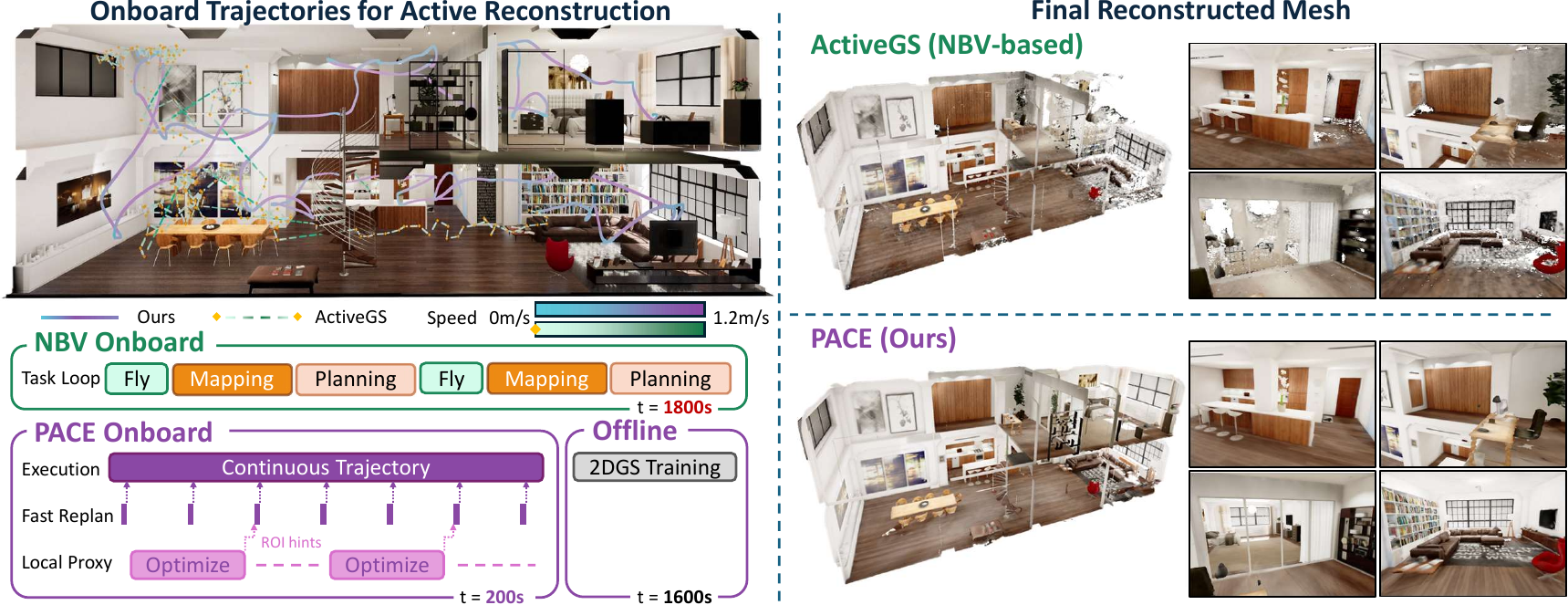}
    \captionof{figure}{PACE combines continuous online data collection
    with offline reconstruction, using asynchronous local proxy GS
    feedback to guide replanning.
    Left: Trajectories and workflows of PACE and NBV-based method ActiveGS.
    Right: Reconstructed meshes under the same total budget.
    PACE achieves more complete reconstruction with 200 s of online
    data collection and 1600 s of offline reconstruction.}
    \label{fig:teaser}
\end{strip}

\input{sec/0_abstract}
\input{sec/1_intro}
\input{sec/2_method}
\input{sec/3_experiments}
{
    \small

    \section*{Acknowledgments}
    We would like to sincerely thank Yunshu Zhong for her valuable
    assistance in processing and visualizing our UAV trajectories.

    \section*{LLM Usage Statement}
    The authors used ChatGPT and DeepSeek for manuscript
    feedback, editing, and assistance in refining experimental
    designs, workflows, and analyses. OpenAI Codex was used
    for code generation and debugging, and ChatGPT for
    illustrative figure generation and refinement. All
    AI-assisted content was reviewed and verified by the authors.

    \bibliographystyle{ieeenat_fullname}
    \bibliography{main}
}

\end{document}

%% file: sec/0_abstract.tex
\begin{abstract}
Active reconstruction with UAVs requires informative observations within limited flight time. Sequential mapping, planning, and execution interrupt acquisition, whereas efficient exploration alone leaves spatial coverage gaps and insufficient multi-view constraints. We introduce \textbf{PACE}, a general framework that unifies efficient continuous exploration with asynchronous reconstruction feedback. PACE maintains rapid exploration while selectively augmenting its routes to meet reconstruction needs within motion budgets. Route-conditioned view augmentation balances marginal coverage gains against insertion costs to fill spatial gaps. A lightweight local Gaussian proxy assesses regional observation demand through held-out geometric improvements from additional supervision. Its asynchronous feedback guides viewpoint and trajectory adjustments without blocking replanning or flight. The collected RGB-D images and camera poses are used to optimize a 2D Gaussian splatting model offline for high-fidelity reconstruction. Experiments on Replica and our large-scale indoor benchmark \textbf{ActAirsim} show that PACE substantially reduces online acquisition time while improving coverage and rendering quality under equal total time budgets. Real-world UAV experiments further demonstrate the practical feasibility of our continuous acquisition pipeline.
\end{abstract}

%% file: sec/1_intro.tex
\section{Introduction}
\label{sec:intro}
Active reconstruction acquires observations for high-quality 3D scene reconstruction through autonomous exploration and view planning. For unmanned aerial vehicles (UAVs), limited flight time requires rapid acquisition of informative observations. Many next-best-view (NBV) methods~\cite{jin2025activegs,li2025active3d,feng2024naruto,chen2025activegamer} combine exploration gains with reconstruction feedback, but execute mapping, planning, and motion sequentially (Fig.~\ref{fig:teaser}). $\mathbb{R}^3$-RECON~\cite{jin2026r3con} removes online radiance-field optimization, but still updates observation statistics before selecting the next view. TRACE~\cite{zheng2026trace} optimizes observations along trajectory segments, but replanning at segment boundaries is gated by the global model updates. These methods reduce online computation or extend acquisition to trajectory segments, but retain sequential update-plan-execute schedules. Repeated pauses consume flight time and slow scene coverage, particularly in large environments with complex topology.

Autonomous exploration methods~\cite{zhou2021fuel,tang2023bubble,bu2025rush,dong2026eden} sustain continuous flight through compact voxel maps and rapid trajectory replanning. However, exploration-centric routing can leave corners and occluded regions insufficiently covered. Even observed surfaces may lack complementary viewing directions and sufficient baselines, and additional multi-view supervision does not benefit all regions equally. Efficient acquisition must therefore identify where supplementary observations are valuable and how to obtain them within motion budgets. Crucially, generating such reconstruction feedback must not introduce a synchronization barrier for planning and flight. The challenge is to allocate supplementary observations selectively while preserving \textit{continuous acquisition}: motion replanning never blocks on reconstruction updates, and reconstruction feedback is consumed opportunistically.

\begin{figure}[ht]
    \centering
    \includegraphics[width=\linewidth]{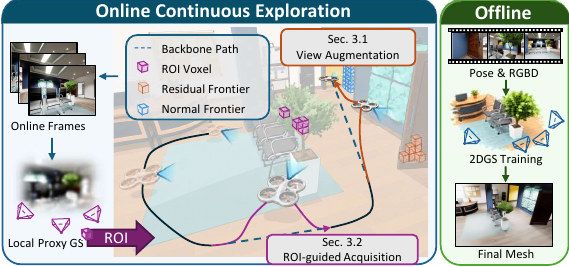}
    \caption{Overview of PACE: Exploration routes are augmented for reconstruction, and local proxy feedback guides acquisition asynchronously. Global 2DGS reconstruction is performed offline.}
    \label{fig:overview}
    \vspace{-10pt}
\end{figure}

We propose PACE (Proxy-Assisted Continuous Exploration for Active Scene Reconstruction, Fig.~\ref{fig:overview}), a continuous acquisition framework that preserves rapid exploration while selectively allocating reconstruction-oriented observations. Motion replanning proceeds without waiting for reconstruction updates. Route-conditioned view augmentation balances marginal coverage beyond baseline and previously selected views against insertion costs to fill spatial gaps. A lightweight local Gaussian proxy measures regional responses to additional supervision through held-out geometric evaluation. The planner uses this asynchronous feedback to exploit available yaw freedom along waypoint-driven trajectories, collecting complementary observations of nearby regions. Short local detours enable closer views to capture finer geometric details. Global 2D Gaussian splatting (2DGS) optimization~\cite{huang20242dgs} is performed offline using the collected RGB-D images and poses.

We evaluate PACE on Replica~\cite{straub2019replica} and ActAirsim, our indoor evaluation environment built in AirSim~\cite{shah2017airsim}. PACE improves exploration completeness and rendering quality over  baselines under the same total time budget, while using less time for online acquisition. Real-world UAV experiments further demonstrate practical applicability.

Our main contributions are:
\begin{itemize}
    \item We propose PACE, an active reconstruction framework that enables rapid, continuous and reconstruction-oriented acquisition. It augments exploration routes within motion budgets and incorporates reconstruction feedback without blocking replanning, achieving high coverage with substantially reduced acquisition time.
    \item We introduce an asynchronous local Gaussian proxy that measures regional responses to additional supervision, guiding targeted supplementary observations according to region-specific reconstruction needs.
    \item We construct ActAirsim, a challenging benchmark featuring large-scale, multi-room indoor environments to facilitate the evaluation of UAV active reconstruction.
\end{itemize}

\section{Related Work}
\subsection{Active Reconstruction}

Active reconstruction guides scene acquisition using representations such as TSDFs~\cite{curless1996orgtsdf}, voxel maps~\cite{elfes1989orgvoxelmap}, NeRF~\cite{mildenhall2021orgnerf}, and Gaussian splatting (GS)~\cite{kerbl2023org3dgs}. Plan3D~\cite{hepp2018plan3d} estimates voxel-level information gain. NARUTO~\cite{feng2024naruto} uses learned reconstruction uncertainty. GS-based systems derive acquisition signals from rendered silhouettes in ActiveGAMER~\cite{chen2025activegamer} and per-Gaussian confidence in ActiveGS~\cite{jin2025activegs}. ActiveSplat~\cite{li2025activesplat} combines completeness cues with Voronoi-based hierarchical exploration, and HGS-Planner~\cite{xu2025hgs} balances coverage and Fisher-information-based quality gains within hierarchical planning. For active view selection methods, navigation between viewpoints is abstracted away to focus on observation utility. FisherRF~\cite{jiang2024fisherrf} uses rendering Jacobians, Gauss-MI~\cite{xie2025gaussmi} evaluates mutual information, and WarpRF~\cite{safadoust2026warprf} measures cross-view consistency. AREA3D~\cite{xu2026area3d} combines feed-forward geometric confidence and vision-language cues.

In practice, integrating these signals requires tight coordination between model updates and motion planning. Serial NBV frameworks strictly wait for global map optimization before selecting the next view and resuming motion~\cite{jin2025activegs, li2025active3d, feng2024naruto, chen2025activegamer}. Even trajectory-level methods like TRACE~\cite{zheng2026trace} optimize a 3D information field, yet replanning at trajectory boundaries remains gated by global map updates. Moreover, while methods like FisherRF and Gauss-MI rely on optimized global scene models for feedback, $\mathbb{R}^3$-RECON~\cite{jin2026r3con} avoids this by maintaining a lightweight voxel-statistics map to evaluate renderability. PACE instead performs controlled comparisons in an asynchronously optimized local Gaussian proxy, prioritizing supplementary observations for regions where additional supervision reduces held-out depth errors. The planner uses available feedback without waiting for proxy updates, and global model optimization is deferred offline.

\begin{figure*}[ht]
    \centering
    \includegraphics[width=0.9\textwidth]{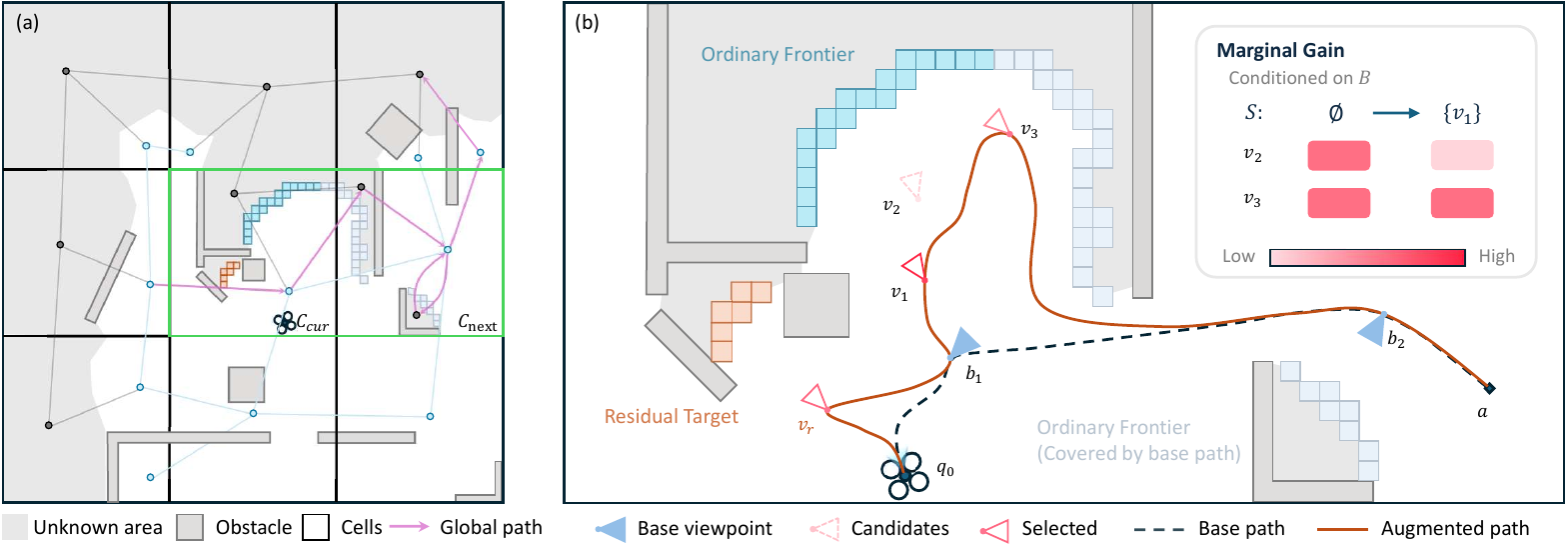}
    \caption{Route-conditioned view augmentation.
    (a) Baseline exploration route and local augmentation scope (green box).
    (b) Complementary views cover gaps at ordinary and residual
    frontiers, balancing coverage beyond the baseline and selected
    views against insertion costs.
    Inset: Selecting $v_1$ reduces the gain of overlapping $v_2$,
    while complementary $v_3$ retains a high gain.}
    \label{fig:c1}
    \vspace{-10pt}
\end{figure*}

\subsection{Autonomous Exploration}
Autonomous exploration focuses on balancing spatial coverage, travel time, and dynamic feasibility to enable rapid mapping and replanning in unknown environments. To achieve efficient traversal, FUEL~\cite{zhou2021fuel} builds an incremental frontier structure and solves an Asymmetric Traveling Salesman Problem (ATSP) to determine global routes. FALCON~\cite{zhang2024falcon} proposes hierarchical space decomposition and a connectivity graph to guide global coverage paths. Bubble Explorer~\cite{tang2023bubble} reduces ray-casting costs using occlusion-free spheres and greedy viewpoint filtering. For faster flight, RUSH~\cite{bu2025rush} combines hierarchical region partitioning with velocity incentives, while EDEN~\cite{dong2026eden} integrates heuristic double-tree routing with joint optimization of aggressive exploration and safe backup trajectories.

While these methods excel at maximizing spatial coverage and minimizing traversal time, such exploration-centric objectives often leave observation gaps, including overlooked residual frontiers and insufficient multi-view constraints. PACE builds upon efficient exploration routes and bridges the gap to high-fidelity reconstruction by introducing targeted, reconstruction-oriented local observations.

%% file: sec/2_method.tex
\section{Method}
\label{sec:method}

PACE is a proxy-assisted general framework for continuous reconstruction-oriented acquisition, combining route-conditioned view augmentation (Sec.~\ref{sec:local_aug}) with asynchronous local reconstruction feedback (Sec.~\ref{sec:proxy_guidance}). We instantiate the exploration backbone with FALCON~\cite{zhang2024falcon} that provides voxel mapping, global route planning, and trajectory generation. Acquisition ends when no active frontiers remain and all planned supplementary views have been executed. The collected RGB-D images and camera poses are then used for offline 2DGS reconstruction (Sec.~\ref{sec:offline_reconstruction}).

\subsection{Route-Conditioned View Augmentation}
\label{sec:local_aug}
\noindent\textbf{Baseline route and complementary candidates.} The exploration backbone maintains a voxel map $\mathcal{M}$ partitioned into cells. Frontiers are extracted by grouping voxels at boundaries between free and unknown space, and candidate viewpoints are sampled to observe them. Global planning determines a coverage route across regions, which guides local viewpoint selection and ordering (Fig.~\ref{fig:c1}(a)). This yields a baseline view set $\mathcal{B}=\{b_1,\ldots,b_m\}$ and an ordered route $P_0=(q_0,b_1,\ldots,b_m,a)$. Each view is parameterized by position and yaw $v=(\mathbf{p},\psi)$, where $q_0$ is the start view and $a$ is an anchor for subsequent route connection.

To compensate for the observation gaps left by exploration-centric routing, we construct two candidate pools (Fig.~\ref{fig:c1}(b)). First, for ordinary frontiers represented in $\mathcal{B}$, valid sampled viewpoints not selected for the baseline form $\mathcal{V}_{\mathrm{ord}}$, providing candidates for complementary coverage. Second, to cover small residual frontiers overlooked by size filtering, we define a local scope comprising the current and next cells, $\Omega_{\mathrm{loc}}=C_{\mathrm{cur}}\cup C_{\mathrm{next}}$. Within $\Omega_{\mathrm{loc}}$, small frontiers and ordinary frontiers without valid views under routine sampling are grouped into residual targets $\mathcal{T}=\{T_1,\ldots,T_J\}$. Guided by estimated frontier normals, we sample viewpoints on the free-space side of each target to form $\mathcal{V}_{\mathrm{res}}$. These two pools are merged and deduplicated into \(\mathcal{V}\). For each candidate $v \in \mathcal{B}\cup\mathcal{V}$, we precompute its expected unknown-space coverage $\mathcal{U}(v)$ and visible target voxels \(\mathcal{R}_j(v)\subseteq T_j\).

\begin{figure*}[ht]
    \centering
    \includegraphics[width=0.9\textwidth]{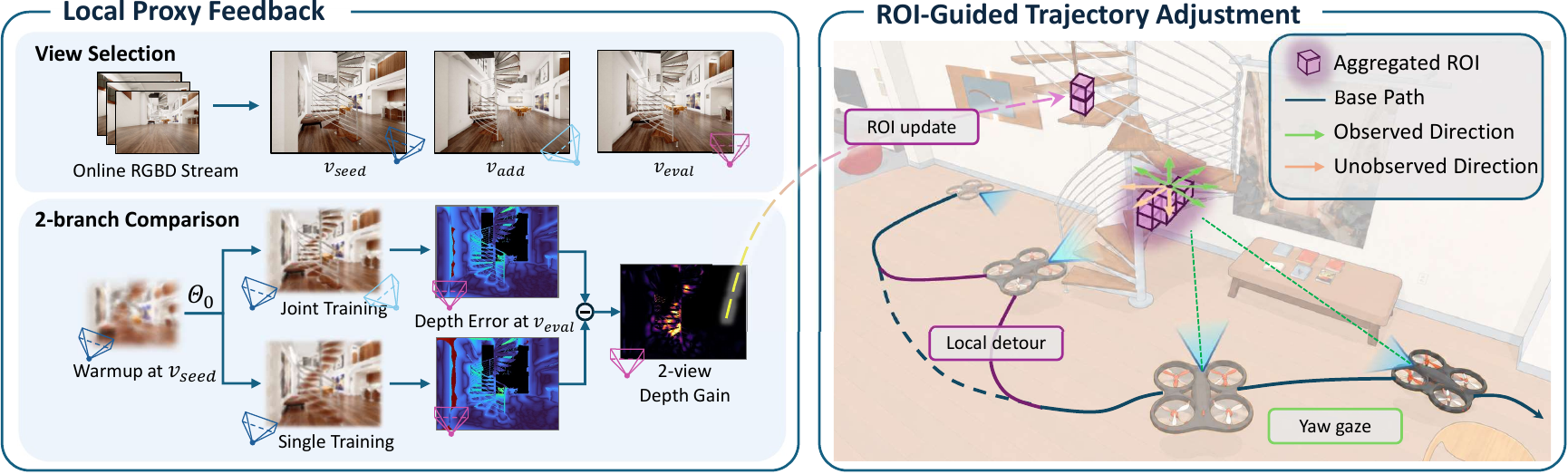}
    \caption{Asynchronous proxy feedback.
    Left: From a shared warmup state, seed-only and joint supervision
    are compared at a held-out view; positive depth-error reductions
    are fused into ROIs.
    Right: ROIs guide yaw gaze and local detours under motion budgets.}
    \label{fig:c2}
    \vspace{-10pt}
\end{figure*}

\noindent\textbf{Route-conditioned submodular coverage.}
To favor complementary observations, the joint coverage utility of a view set $A$ is defined as
\begin{equation}
f(A)=\alpha\left|\bigcup_{v\in A}\mathcal{U}(v)\right|
+\beta\sum_{j=1}^{J}
\frac{\left|\bigcup_{v\in A}\mathcal{R}_j(v)\right|}{|T_j|},
\label{eq:coverage_utility}
\end{equation}
where $\alpha,\beta\geq 0$ balance unknown-space and residual-target coverage, and the second term normalizes coverage by target size to avoid bias toward larger residual targets.

Given baseline views $\mathcal B$ and additions $S_k$ selected
so far, the marginal gain of a candidate
$v\in\mathcal V\setminus S_k$ is
\begin{equation}
g(v\mid\mathcal B\cup S_k)
=
f(\mathcal B\cup S_k\cup\{v\})
-
f(\mathcal B\cup S_k).
\label{eq:marginal_gain}
\end{equation}
This excludes coverage already expected from both the baseline
and selected additions. Since $f$ is a nonnegative weighted coverage function, it is monotone submodular. Conditioning on the fixed baseline $\mathcal{B}$ preserves this property: a candidate's marginal gain cannot increase as the selected set grows (Fig.~\ref{fig:c1}(b) inset).

\noindent\textbf{Motion-aware route augmentation.}
Let $c(u,w)$ estimate travel time along a spatial path. The insertion cost of a candidate $v$ into the current route $P_k$ is:
\begin{equation}
\delta(v;P_k)=
\min_{(u,w)\in E_{\mathrm{feas}}(v,P_k)}
\bigl[c(u,v)+c(v,w)-c(u,w)\bigr]_{+},
\label{eq:insertion_cost}
\end{equation}
where $E_{\mathrm{feas}}(v,P_k)$ contains route edges permitting feasible insertion of $v$, and $[x]_{+}=\max\{0,x\}$. Candidates without feasible insertions are excluded.

Motivated by marginal-density selection in budgeted submodular maximization~\cite{sviridenko2004submod}, we balance marginal coverage against route-dependent cost. Let $\mathcal{E}_k\subseteq\mathcal{V}\setminus S_k$ denote candidates passing gain, reachability, and motion-budget checks. We select:
\begin{equation}
v_{k+1}\in\operatorname*{arg\,max}_{v\in\mathcal{E}_k}
\frac{g(v\mid\mathcal{B}\cup S_k)}
{\delta(v;P_k)+\varepsilon_c},
\label{eq:gain_cost_selection}
\end{equation}
where $\varepsilon_c>0$ prevents division by zero. During selection, each selected view is inserted at its minimum-cost feasible position, preserving baseline order. We update the route and coverage unions and reevaluate gains and costs for subsequent selections within the per-cycle motion budget. The augmented route is then passed to the B-spline trajectory planner.

\subsection{Proxy-Assisted Acquisition}
\label{sec:proxy_guidance}
To allocate supplementary observations selectively, we use a lightweight local Gaussian proxy based on SplaTAM~\cite{keetha2024splatam} to assess regional responses to additional view supervision. Reductions in held-out depth error provide an empirical signal for prioritizing regions where further observations may improve reconstruction. We combine this response with directional coverage to guide trajectory adjustments under motion budgets. Proxy updates run asynchronously, and each planning cycle uses the latest available feedback without waiting for proxy completion.

\noindent\textbf{Controlled proxy feedback.}
Each comparison uses three collected RGB-D views with overlapping visibility and suitable translational baselines: \(v_{\mathrm{seed}}\) for initialization and base supervision, \(v_{\mathrm{add}}\) for additional supervision, and \(v_{\mathrm{eval}}\) held out from both. We initialize a sparse proxy from seed depth and warm it up with seed RGB-D supervision to obtain \(\Theta_0\). Starting from identical model parameters and optimizer states, we train two branches:
\begin{equation}
\begin{aligned}
\Theta_{\mathrm{seed}}
&=\operatorname{Opt}_{N}
\bigl(\Theta_0;\mathcal{L}_{\mathrm{seed}}\bigr),\\
\Theta_{\mathrm{joint}}
&=\operatorname{Opt}_{N}\left(
\Theta_0;
\frac{\mathcal{L}_{\mathrm{seed}}+\mathcal{L}_{\mathrm{add}}}{2}
\right).
\end{aligned}
\label{eq:proxy_branch_training}
\end{equation}
Here, \(\operatorname{Opt}_N\) performs \(N\) gradient updates with fixed camera poses, and \(\mathcal{L}_i\) combines photometric and relative depth errors over valid-depth pixels.

For \(h\in\{\mathrm{seed},\mathrm{joint}\}\), let \(\widehat{D}_{\mathrm{eval}}^{\Theta_h}\) and \(D_{\mathrm{eval}}\) denote rendered and measured depths at \(v_{\mathrm{eval}}\). After clamping depths to a positive lower bound, we define the absolute log-depth error and weighted positive improvement as:
\begin{align}
e_h(u)
&=
\left|
\log \widehat{D}_{\mathrm{eval}}^{\Theta_h}(u)
-
\log D_{\mathrm{eval}}(u)
\right|,
\label{eq:proxy_error}\\
s_{\mathrm{eval}}(u)
&=
w_{\mathrm{eval}}(u)
\left[
e_{\mathrm{seed}}(u)-e_{\mathrm{joint}}(u)
\right]_+.
\label{eq:proxy_response}
\end{align}
where \(u\) indexes pixels with valid depth. The reliability weight \(w_{\mathrm{eval}}\) attenuates the response based on measurement distance, suppressing unreliable estimates from far-away surfaces. This response \(s_{\mathrm{eval}}\) captures positive reductions in held-out depth error from additional view supervision (Fig.~\ref{fig:c2}).

\noindent\textbf{Spatial observation demand.}
We back-project these responses using depth and pose of \(v_{\mathrm{eval}}\) into the planning voxel map. We temporally fuse voxel responses with decay and cluster
repeatedly supported, high-response voxels into regions of interest (ROIs) \(\mathcal{O}_{\ell}\). For each ROI $\mathcal O_\ell$, we measure directional coverage
over its voxel set $\mathcal X_\ell$.
Each voxel $x$ maintains a set $\mathcal H_x$ of observed surface-to-camera direction bins, initialized from contributing held-out views and updated with subsequent observations of $x$. We define directional coverage $\kappa_\ell$ and observation demand $\nu_\ell$ as
\begin{align}
\kappa_\ell
&= \frac{1}{|\mathcal X_\ell|}
\sum_{x\in\mathcal X_\ell}
\frac{|\mathcal H_x|}{N_{\mathrm{bin}}},
\label{eq:kappa}\\
\nu_\ell
&= \bar{\sigma}_\ell(1-\kappa_\ell),
\label{eq:nu}
\end{align}
where $N_{\mathrm{bin}}=36$ and $\bar{\sigma}_\ell$ is the ROI mean of voxel responses fused from $s_{\mathrm{eval}}$. Repeated observations within the same bin do not increase coverage, while diverse observations reduce demand. ROI evidence persists in the spatial field across replans, allowing valid regions to guide later passes.

\noindent\textbf{ROI-guided trajectory adjustment.}
For each ROI, we sample closer, ROI-facing views $q_d$ near the route. The extra travel time $\Delta T(q_d)$ is computed by inserting $q_d$ between the current position and the next target, using the same travel-time difference as in Eq.~\ref{eq:insertion_cost}. Then we rank admissible candidates by their demand-driven geometric gain per unit of extra time:
\begin{equation}
J_{\ell}^{\mathrm{detour}}(q_d)
= \frac{
\nu_{\ell}\Delta r_{\ell}(q_d)
w_{\mathrm{dir}}(q_d,\ell)
}{
\Delta T(q_d)+\varepsilon_T
},
\label{eq}
\end{equation}
where $\Delta r_{\ell}(q_d)>0$ is the reduction in viewing distance to the ROI center relative to the closest route sample, and $\varepsilon_T>0$ stabilizes the denominator. We set $w_{\mathrm{dir}}(q_d,\ell)=1+\min\{2\theta_\ell(q_d)/\pi,1\}$, where $\theta_\ell(q_d)$ is the minimum angular separation from recorded viewing directions.

The highest-scoring admissible detour becomes the temporary next target. If no detour is accepted, we consider yaw-gaze-only guidance. For either mode, ROI-facing yaw references are blended with the nominal yaw under yaw-rate and terminal-orientation constraints to exploit available yaw freedom. Without usable feedback, the planner simply follows the augmented route in Sec.~\ref{sec:local_aug}.

\subsection{Offline 2DGS Reconstruction}
\label{sec:offline_reconstruction}

We use the 2DGS backend of AGS-Mesh~\cite{ren2025agsmesh} for offline reconstruction from all training RGB-D frames and their camera poses. Each optimization step uses one sampled view. After optimization, we fuse the rendered RGB-D images into a TSDF volume and extract the final mesh.

\begin{table*}[t]
    \caption{Quantitative comparison on Replica and ActAirsim.
    Best in bold, second best underlined.}
    \label{tab:main_comparison}
    \centering
    \small
    \setlength{\tabcolsep}{4pt}
    \renewcommand{\arraystretch}{1.0}

    \begin{tabular}{@{}llcccccccc@{}}
        \toprule
        Dataset & Method
        & Comp.(cm) $\downarrow$
        & Ratio(\%) $\uparrow$
        & PSNR $\uparrow$
        & SSIM $\uparrow$
        & LPIPS $\downarrow$
        & $T_c$ (s)
        & $T_r$ (s)
        & $T_c+T_r$ (s) \\
        \midrule

        \multirow{5}{*}{Replica}
        & ActiveGAMER
        & 2.986 & 90.175
        & 20.825 & 0.841 & 0.256
        & 580.0 & /
        & \multirow{5}{*}{580.0} \\

        & ActiveGS
        & 2.114 & 94.211
        & 23.060 & 0.845 & 0.279
        & 580.0 & / & \\

        & $\mathbb{R}^{3}$-RECON
        & \textbf{1.763} & \underline{96.254}
        & \underline{23.595} & \underline{0.882} & \underline{0.147}
        & 522.0 & 58.0 & \\

        & TRACE
        & 2.886 & 91.813
        & 23.321 & 0.860 & 0.238
        & 580.0 & / & \\

        & \textbf{Ours}
        & \underline{1.855} & \textbf{96.470}
        & \textbf{24.818} & \textbf{0.897} & \textbf{0.139}
        & 57.0 & 523.0 & \\

        \midrule

        \multirow{5}{*}{ActAirsim}
        & ActiveGAMER
        & 160.703 & 45.727
        & 14.704 & 0.545 & 0.398
        & 1840.0 & /
        & \multirow{5}{*}{1840.0} \\

        & ActiveGS
        & 37.330 & 65.172
        & 18.080 & 0.642 & 0.444
        & 1840.0 & / & \\

        & $\mathbb{R}^{3}$-RECON
        & \underline{7.710} & \underline{74.350}
        & \underline{19.679} & \underline{0.733} & \underline{0.375}
        & 1288.0 & 552.0 & \\

        & TRACE
        & 48.602 & 65.211
        & 17.099 & 0.605 & 0.447
        & 1840.0 & / & \\

        & \textbf{Ours}
        & \textbf{3.341} & \textbf{88.525}
        & \textbf{22.251} & \textbf{0.792} & \textbf{0.305}
        & 248.0 & 1592.0 & \\

        \bottomrule
    \end{tabular}
\end{table*}

\begin{table}[t]
    \caption{Ablation study on Replica (top) and ActAirsim (bottom) under equal
    total time budgets.}
    \label{tab:ablation}
    \centering
    \footnotesize
    \setlength{\tabcolsep}{2pt}
    \renewcommand{\arraystretch}{1.0}

    \begin{tabular}{@{}lccccccc@{}}
        \toprule
        Method
        & \shortstack{Comp.$\downarrow$}
        & \shortstack{Ratio$\uparrow$}
        & PSNR$\uparrow$
        & SSIM$\uparrow$
        & LPIPS$\downarrow$
        & \shortstack{$T_c$}
        & \shortstack{$T_r$} \\
        \midrule

        FALCON
        & 3.271 & 89.886
        & 20.634 & 0.826 & 0.242
        & 20.4 & 559.6 \\

        w/o proxy
        & \underline{2.376} & \underline{94.390}
        & 23.520 & 0.882 & \underline{0.156}
        & 35.7 & 544.3 \\

        w/o aug
        & 2.382 & 93.555
        & \underline{23.680} & \underline{0.884} & 0.165
        & 30.7 & 549.3 \\

        \textbf{Ours}
        & \textbf{1.855} & \textbf{96.470}
        & \textbf{24.818} & \textbf{0.897} & \textbf{0.139}
        & 57.0 & 523.0 \\

        \midrule

        FALCON
        & 4.024 & 80.147
        & 18.031 & 0.686 & 0.411
        & 185.0 & 1655.0 \\

        w/o proxy
        & \underline{3.419} & \underline{88.475}
        & 20.900 & 0.763 & 0.318
        & 227.2 & 1612.8 \\

        w/o aug
        & 3.645 & 87.862
        & \underline{21.161} & \underline{0.773} & \underline{0.317}
        & 224.2 & 1615.8 \\

        \textbf{Ours}
        & \textbf{3.341} & \textbf{88.525}
        & \textbf{22.251} & \textbf{0.792} & \textbf{0.305}
        & 248.0 & 1592.0 \\

        \bottomrule
    \end{tabular}
\end{table}

%% file: sec/3_experiments.tex
\section{Experiments}

\subsection{Experimental Setup}

\noindent\textbf{Implementation details.}
We use a voxel map with a resolution of $0.1\,\mathrm{m}$ and set the coverage weights to \(\alpha=1\) and \(\beta=200\), accounting for FALCON's baseline size filtering of 100 voxels. The estimated additional motion time per planning cycle is capped at twice the baseline route time for route augmentation. The local proxy is initialized from seed depth at $320\times240$ resolution with an 8-pixel sampling stride. We perform 30 warm-up optimization steps and 60 additional steps per branch.
ROI guidance uses an extra-time budget of $5\,\mathrm{s}$.

\noindent\textbf{Simulator Setup.}
Simulations are conducted in AirSim~\cite{shah2017airsim}. Replica scenes are imported as static meshes. The PX4-controlled UAV has a $27\,\mathrm{cm}$ wheelbase and a fixed forward-facing RGB-D camera operating at $640\times480$ resolution and 20\,Hz, with horizontal and vertical fields of view of $90^\circ$ and $73.74^\circ$. Maximum speed, acceleration, and yaw rate are limited to $1.2\,\mathrm{m/s}$, $1.2\,\mathrm{m/s^2}$, and $0.8\,\mathrm{rad/s}$, respectively. Camera poses are provided by AirSim ground truth.

\noindent\textbf{Datasets and ActAirsim Benchmark.}
We evaluate on eight commonly used Replica scenes and introduce ActAirsim to assess active UAV reconstruction in larger indoor environments with complex topology. ActAirsim contains six single-floor and two two-floor scenes, averaging $230\,\mathrm{m}^2$---approximately nine times the average area of our Replica subset ($25.5\,\mathrm{m}^2$). Multi-room layouts and cross-floor connections challenge complete coverage under limited collection time. We will release the scene assets and evaluation pipeline, including 500 fixed RGB-D test views with camera parameters per scene and ground-truth point clouds of interior surfaces.

\noindent\textbf{Baselines and Evaluation Protocol.}
We compare with ActiveGAMER~\cite{chen2025activegamer}, ActiveGS~\cite{jin2025activegs}, $\mathbb{R}^3$-RECON~\cite{jin2026r3con}, and TRACE~\cite{zheng2026trace}. For waypoint-based baselines, we preserve waypoint order and generate polynomial trajectories under identical UAV motion constraints. Results are compared under equal per-scene time budgets $T=T_{\mathrm c}+T_{\mathrm r}$, where $T_{\mathrm c}$ includes online motion, planning, and mapping waits, and $T_{\mathrm r}$ denotes offline reconstruction. Total budget is determined by PACE's acquisition time plus measured offline reconstruction time for 2,500 training iterations on Replica or 8,000 on ActAirsim. ActiveGAMER, ActiveGS, and TRACE use the entire budget online ($T_{\mathrm r}=0$), whereas PACE and $\mathbb{R}^3$-RECON divide it between acquisition and offline reconstruction. Online global GS optimization and offline reconstruction run on the same NVIDIA L40 server, with images and poses transmitted for online optimization. Reported times exclude waiting due to network transfers.

For $\mathbb{R}^3$-RECON, we select $T_{\mathrm c}/T=0.7$ for ActAirsim and $T_{\mathrm c}/T=0.9$ for Replica from a preliminary single-scene sweep over $\{0.4,\ldots,0.95\}$ to balance completeness and rendering quality, and fix this ratio within each dataset. During simulation, PACE's local proxy GS runs asynchronously alongside AirSim on a workstation equipped with an NVIDIA RTX 5090D GPU.

\noindent\textbf{Evaluation Metrics.}
We evaluate online observation coverage using nearest-neighbor distances from ground-truth interior surface points to the point cloud back-projected from collected RGB-D observations. We report Completion (mean distance, cm) and Completion Ratio (percentage within $5\mathrm{cm}$). Rendering quality is measured using PSNR, SSIM, and LPIPS on fixed sets of randomly sampled novel views: 200 per Replica scene and 500 per ActAirsim scene.

\subsection{Simulation Experiments}
\begin{figure}[ht]
    \centering
    \includegraphics[width=0.45\textwidth]{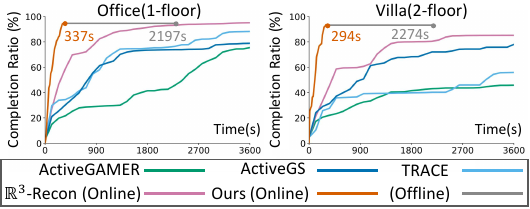}
    \caption{Online exploration progress (baselines up to 3600\,s).
    $\mathbb{R}^3$-RECON is evaluated online only.
    Gray segments denote PACE's offline stage with unchanged coverage.}
    \label{fig:exploration_progress}
    \vspace{-10pt}
\end{figure}

\begin{figure*}[ht]
    \centering
    \includegraphics[width=0.875\textwidth]{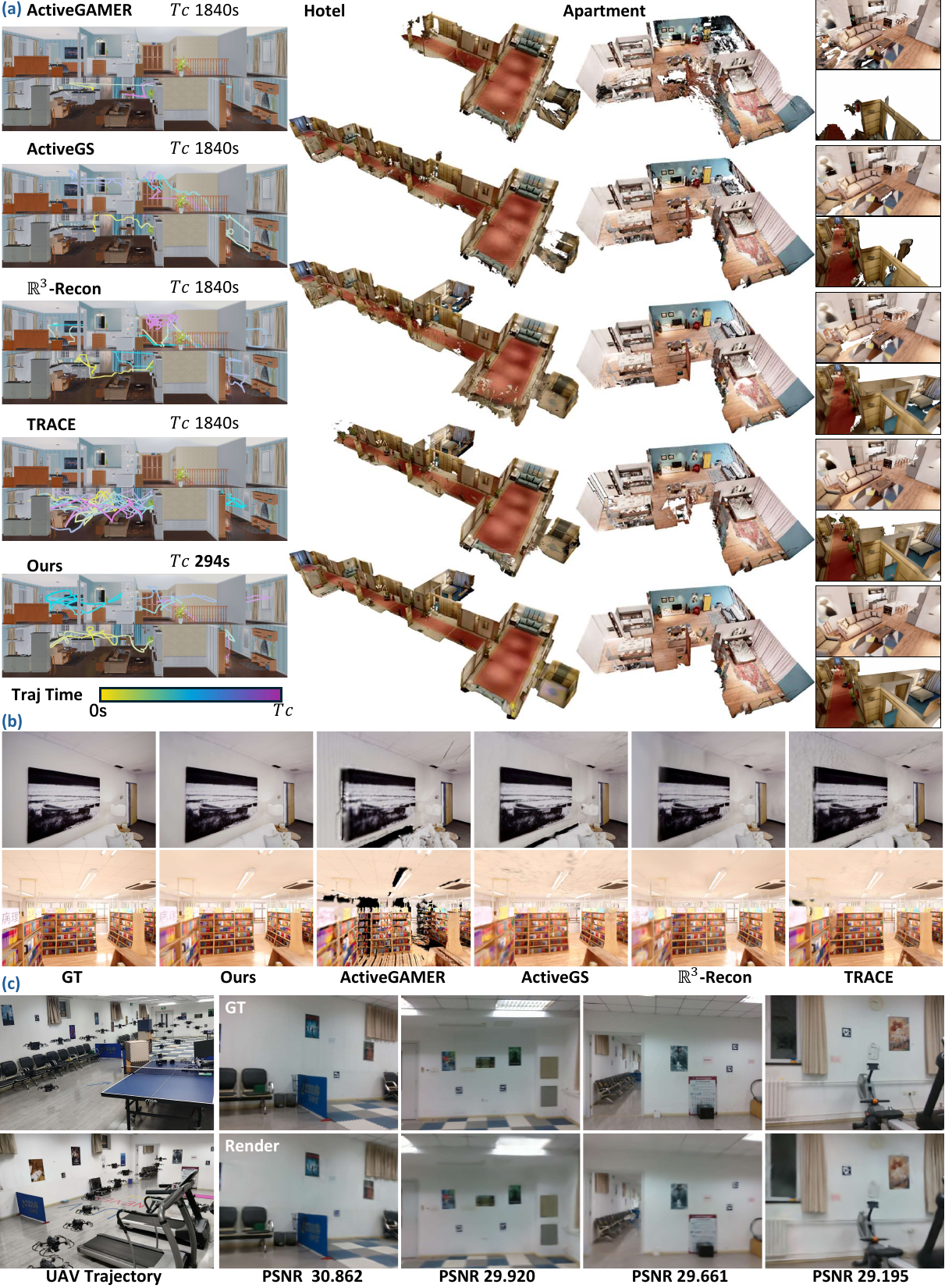}
    \caption{
Qualitative comparisons and real-world deployment.
(a) Villa flight trajectories (left) and reconstructed meshes
of Hotel and Apartment with close-up views (right).
Trajectories are colored by time and shown up to the annotated
$T_{\mathrm c}$. (All baselines are run for 1840s, while mesh and novel-view comparisons in (a,b) follow the equal-total-time protocol.)
(b) Novel-view RGB renderings in Replica Room0 (top) and
ActAirsim Library (bottom).
(c) Real-world UAV deployment: flight trajectory and held-out view renderings.
}
    \label{fig:qualitative}
    \vspace{-10pt}
\end{figure*}

\noindent\textbf{Exploration Efficiency and Coverage.}
Table~\ref{tab:main_comparison} shows that PACE achieves high observed-surface coverage on both datasets under
equal time budgets, while requiring substantially less
online acquisition time.
Fig.~\ref{fig:exploration_progress} compares coverage progress
in Office and Villa, allowing the baselines up to 3600\,s of
online acquisition. PACE completes collection in 337\,s and
294\,s, respectively, exceeding 90\% coverage in both scenes,
whereas the baselines progress substantially more slowly.
Fig.~\ref{fig:qualitative}(a) shows Villa trajectories up to
each method's annotated $T_{\mathrm c}$.
Global coverage planning and local view augmentation promote
efficient coverage, and fast replanning and asynchronous
proxy feedback support continuous acquisition.

\noindent\textbf{Reconstruction Quality.}
Under equal total time budgets, PACE achieves the best average
novel-view rendering metrics on both datasets, outperforming
the NBV-based methods and trajectory-based TRACE
(Table~\ref{tab:main_comparison}).
The meshes and close-up views of Hotel and Apartment in
Fig.~\ref{fig:qualitative}(a) show more complete scene structures
with fewer missing or fragmented surfaces.
Fig.~\ref{fig:qualitative}(b) compares novel-view RGB renderings
in Replica Room0 and ActAirsim Library, showing clearer visual
details and fewer rendering artifacts.

\begin{table}[t]
    \caption{Supplementary view selection ablation, averaged over
    four scenes with three runs each.}
    \label{tab:ablation_sensitivity}
    \centering
    \small
    \setlength{\tabcolsep}{2pt}
    \renewcommand{\arraystretch}{1.0}
    \resizebox{\columnwidth}{!}{%
    \begin{tabular}{@{}lcccccc@{}}
        \toprule
        Method
        & Comp.$\downarrow$
        & Ratio$\uparrow$
        & PSNR$\uparrow$
        & SSIM$\uparrow$
        & LPIPS$\downarrow$
        & $T_c$$\downarrow$ \\
        \midrule

        Static gains
        & 3.453 & 88.627 & 21.720
        & 0.835 & 0.216 & 126.0 \\

        Random ROI
        & 3.051 & 90.298 & 22.023
        & 0.834 & 0.152 & 126.0 \\

        \textbf{PACE}
        & \textbf{2.999} & \textbf{90.728} & \textbf{22.811}
        & \textbf{0.845} & \textbf{0.138} & 126.0 \\

        \bottomrule
    \end{tabular}%
    }
\end{table}

To control for reconstruction backend and training differences, we retrain AGS-Mesh from scratch on each method’s observations from Table~\ref{tab:main_comparison}, using matched per-scene iteration budgets. PACE retains its advantage under this common setup, particularly on ActAirsim (Table ~\ref{tab:unified_backend}). These results support the effectiveness of combining dense observations along continuous trajectories with targeted supplementary views to address observation gaps.

\begin{table}[t]
\centering
\small
\setlength{\tabcolsep}{3pt}
\caption{Rendering quality with a shared AGS-Mesh backend
and matched per-scene iteration budgets.}
\label{tab:unified_backend}
\begin{tabular}{@{}llccc@{}}
\toprule
Dataset & Method & PSNR $\uparrow$ & SSIM $\uparrow$ & LPIPS $\downarrow$ \\
\midrule
\multirow{5}{*}{Replica}
 & ActiveGS    & 23.275 & 0.880 & 0.175 \\
 & ActiveGAMER & 22.839 & 0.876 & 0.176 \\
 & $\mathbb{R}^3$-RECON  & 23.894 & \underline{0.889} & \underline{0.141} \\
 & TRACE       & \underline{24.296} & 0.886 & \textbf{0.139} \\
 & PACE        & \textbf{24.818} & \textbf{0.897} & \textbf{0.139} \\
\midrule
\multirow{5}{*}{ActAirsim}
 & ActiveGS    & 18.207 & 0.682 & 0.421 \\
 & ActiveGAMER & 14.524 & 0.560 & 0.514 \\
 & $\mathbb{R}^3$-RECON    & \underline{19.715} & \underline{0.736} & \underline{0.385} \\
 & TRACE       & 17.593 & 0.632 & 0.438 \\
 & PACE        & \textbf{22.251} & \textbf{0.792} & \textbf{0.305} \\
\bottomrule
\end{tabular}
\end{table}

\begin{figure}[ht]
    \centering
    \includegraphics[width=0.45\textwidth]{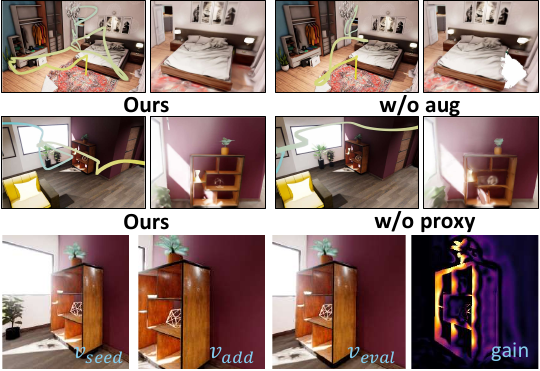}
    \caption{Qualitative ablations of PACE. Each pair shows the flight trajectory and local mesh. Last row shows views used in the proxy comparison, followed by the resulting geometric gain map.}
    \label{fig:ablation}
    \vspace{-10pt}
\end{figure}

\subsection{Ablation Study}
\noindent\textbf{Module contributions.}
Table~\ref{tab:ablation} and Fig.~\ref{fig:ablation} show module ablation results. FALCON serves as the exploration-only baseline. All variants use the same 2DGS backend and are evaluated under equal total time budgets. Acquisition terminates adaptively, with the remaining budget allocated to offline reconstruction. PACE spends longer on acquisition to collect supplementary observations.

Removing route-conditioned view augmentation
(Sec.~\ref{sec:local_aug}, \emph{w/o aug}) leaves incomplete meshes, highlighting its role in filling spatial coverage gaps. Removing proxy-assisted acquisition (Sec.~\ref{sec:proxy_guidance}, \emph{w/o proxy}) reduces rendering and mesh fidelity, supporting the value of proxy-guided supplementary observations. The bottom row of Fig.~\ref{fig:ablation} visualizes a proxy triplet and the resulting geometric gain map, illustrating how additional supervision reveals regional observation needs. Combining both modules improves coverage and rendering quality.

\noindent\textbf{Supplementary view selection.}
Table~\ref{tab:ablation_sensitivity} further isolates the selection strategies under strictly matched acquisition times. \emph{Static gains} fixes the coverage gain to \(g(v\mid\mathcal{B})\), removing the marginal discount for overlapping views. \emph{Random ROI} replaces the proxy-prompted ROIs with randomly sampled raycast targets on mapped surfaces while preserving the same action type and feasibility constraints. Compared to \emph{static gains}, PACE’s dynamic marginal update improves coverage and rendering. Compared to \emph{random ROI}, PACE achieves better rendering quality with comparable coverage, demonstrating that proxy feedback successfully guides more informative observation targets.

\subsection{Real-World Experiments}
\label{sec:real_world}
We deploy PACE in a $24.4 \times 15.4 \times 3.2\,\mathrm{m}$
two-room environment using a UAV equipped with an Intel RealSense
D435 RGB-D camera ($640 \times 480$) and a Livox MID-360 LiDAR.
The LiDAR is used solely for localization with
FAST-LIO~\cite{xu2021fastlio}, while RGB-D observations support
planning-map updates and reconstruction.
Planning and asynchronous proxy optimization run onboard a Jetson Orin NX. PACE's mean and 95th-percentile replanning latencies are 18.29 and 45.65 ms, respectively, compared with 14.87 and 27.47 ms for FALCON. Asynchronous proxy updates average 3.84 s and require 872 MB of peak GPU memory.

The UAV records RGB-D data at $30\,\mathrm{Hz}$, collecting
5783 frames in $T_{\mathrm c}=193\,\mathrm{s}$.
Using the recorded RGB-D images and odometry poses, we optimize
an offline 2DGS model with 5204 training frames on an NVIDIA
L40 GPU in $T_{\mathrm r}=43\,\mathrm{min}$.
Evaluation on 579 held-out views yields a PSNR of
$25.728\,\mathrm{dB}$, SSIM of $0.874$, and LPIPS of $0.271$.
Fig.~\ref{fig:qualitative}(c) shows the flight trajectory and
held-out novel-view renderings, demonstrating the feasibility
of our framework without motion capture.

\section{Conclusion and Discussion}
We presented PACE, a continuous acquisition framework that directs supplementary observations toward spatial coverage gaps and regional reconstruction needs while keeping motion replanning free of reconstruction-update barriers. Experiments on Replica and ActAirsim demonstrate reduced online collection time and improved coverage and reconstruction under equal time budgets. Real-world experiments further validate deployability, achieving high-fidelity novel-view rendering using purely onboard LiDAR-inertial odometry without motion capture.

While our acquisition objective focuses on coverage and geometric complementarity, it does not explicitly model motion blur or pose uncertainty. Consequently, global geometric consistency remains sensitive to image degradation, depth noise, and odometry drift. Future work will integrate observation quality and pose uncertainty into acquisition planning to enhance global robustness.

\clearpage

\clearpage